\documentclass[letterpaper,10pt,conference]{ieeeconf}

\IEEEoverridecommandlockouts
\usepackage{amsmath}
\usepackage{amssymb}
\usepackage{bm}
\usepackage{booktabs}
\usepackage{graphicx}
\usepackage{xcolor}
\title{\LARGE \bf
Learning Motion Priors for Robust Human-Like Path-Conditioned Humanoid Whole-Body Control
}

\author{Hang Zhou\textsuperscript{1,2}, Zhenqi Wei\textsuperscript{2}, Peiwen Lin\textsuperscript{2}, and Chuang Wang\textsuperscript{2}}

\begin{document}

\maketitle
\footnotetext[1]{School of Aeronautics and Astronautics, Zhejiang University, China. Email: \texttt{12324046@zju.edu.cn}.}
\footnotetext[2]{AGIBOT.}
\thispagestyle{empty}
\pagestyle{empty}

\begin{abstract}
    Human-like path-conditioned humanoid locomotion presents two challenges. Local path commands underspecify whole-body coordination, and closed-loop policy adaptation can degrade motion priors learned from human demonstrations. We propose a three-stage framework that transfers human locomotion priors to path-conditioned whole-body control. First, a state-conditioned motion encoder and an auxiliary reconstruction objective learn a control-oriented representation that retains whole-body motion information. Second, cross-condition latent distillation transfers this representation to a path encoder. Third, differentiable world-model gradients jointly optimize the path encoder and action decoder on student-visited states, while teacher–student alignment on both offline and online state distributions helps preserve the learned motion prior. We further introduce bounded path augmentation derived from execution residuals to improve robustness to command perturbations. On 100 paired simulation trajectories, closed-loop optimization reduces planar velocity and whole-body position errors by approximately 49\% and 58\%, respectively, compared with offline distillation. The resulting policy supports multidirectional locomotion and continuous gait transitions without an online motion generator or explicit whole-body references. We deploy the policy on a 29-DoF A3 humanoid at 50 Hz with a mean onboard inference time of 2.286 ms.
\end{abstract}

\section{Introduction}
\label{sec:introduction}

Advances in reinforcement learning and robot control have enabled dynamic walking, balance, and complex motor skills in humanoid robots. Natural locomotion requires whole-body coordination beyond stable gait execution. Human walking couples periodic leg motion with arm swing, trunk adjustments, and spatiotemporal coordination across joints, particularly during changes in travel direction, speed, and locomotion mode. Handcrafted rewards typically target velocity tracking, stability, and energy consumption, making these coordination patterns difficult to specify~\cite{viceconte2022adherent,zhang2026wholebody}. Large-scale human motion capture provides examples of these patterns for learning human-like whole-body control.

Research ranging from motion imitation in physics-based characters~\cite{peng2018deepmimic,luo2023phc} to high-fidelity tracking on physical humanoids~\cite{ji2024exbody2,liao2026supermimic} shows that human motion references can teach diverse whole-body skills. Full-motion trackers typically require explicit kinematic references, whereas high-level planners for autonomous locomotion often provide velocity commands, goal positions, or local paths. Motion representations~\cite{luo2024pulse}, multimode policy distillation~\cite{he2025hover}, motion completion~\cite{tessler2024maskedmimic}, and generative motion models~\cite{liao2025beyondmimic} have extended these skills to more flexible control tasks. Directly transferring human whole-body motion to a path-conditioned policy while preserving motion quality and closed-loop performance remains an open problem.

A time-parameterized local path provides advance information about travel direction, speed, and body heading, allowing the robot to anticipate multidirectional motion and transitions. The path specifies root-level motion intent while leaving gait phase, joint configuration, and whole-body coordination implicit. The controller must therefore infer coordinated motion from an underspecified command. Offline distillation also exposes the deployed policy to distribution shift and compounding errors~\cite{ross2011dagger,gu2026refinedp}, while direct closed-loop optimization can erode the motion structure learned from human data.

We address these challenges with a three-stage framework. Building on whole-body motion tracking~\cite{liao2026supermimic}, we first use a state-conditioned motion encoder and a reconstruction objective to learn a latent space that supports action generation and retains whole-body motion information. Cross-condition latent distillation then trains a path encoder to map into this space. Finally, gradients from a differentiable world model jointly optimize the path encoder and action decoder from student-visited states. Teacher--student action alignment on offline and online states and motion representation constraints help preserve the learned prior during optimization. Bounded path perturbations derived from execution residuals augment the training inputs while preserving the original whole-body supervision.

\begin{figure*}[t]
    \centering
    \includegraphics[width=0.90\textwidth]{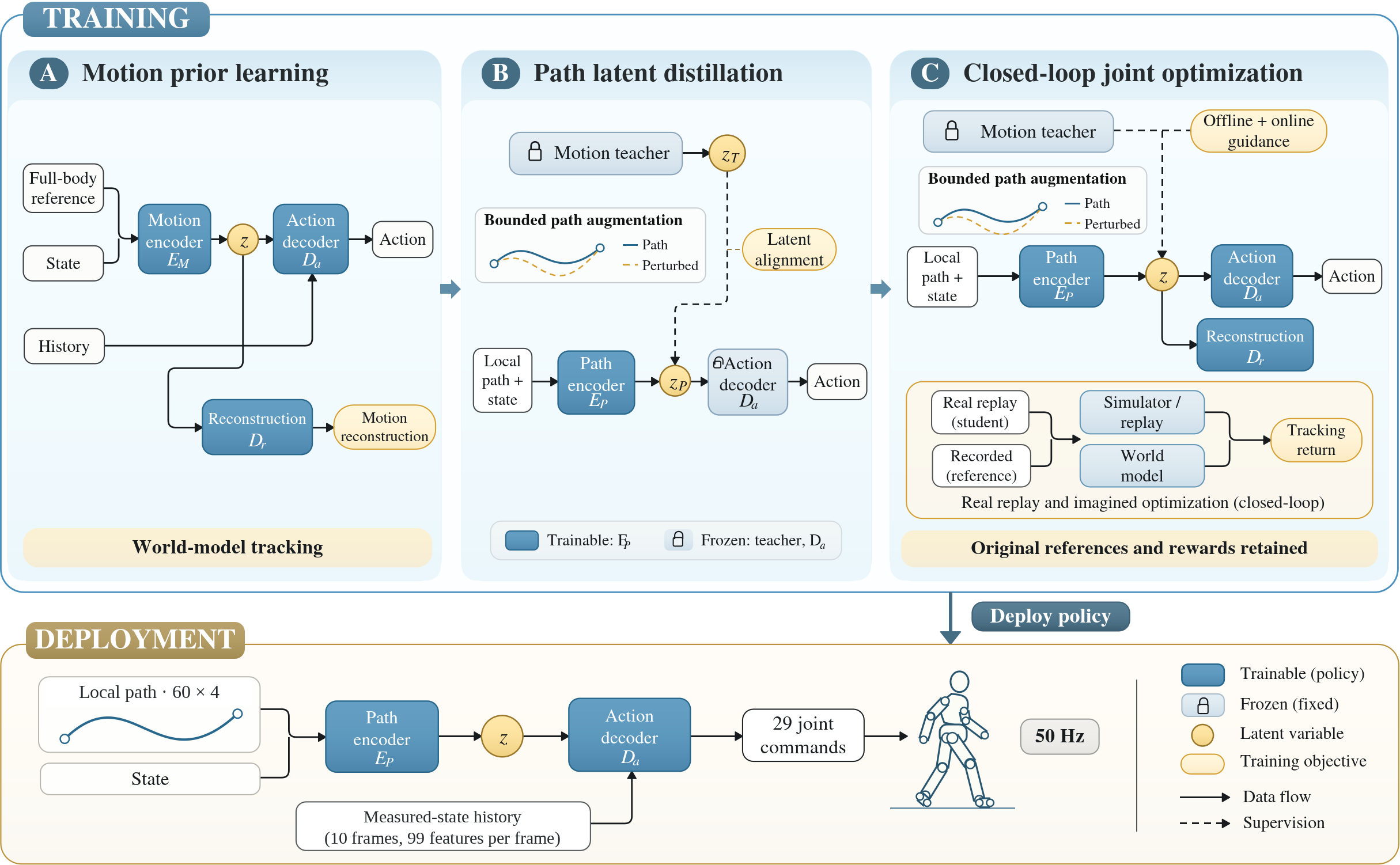}
    \caption{Training and deployment framework. (A) Motion tracking and reconstruction learn a shared control latent. (B) The path encoder learns through distillation with the teacher and action decoder frozen. (C) World-model tracking and motion constraints jointly refine the path encoder and both decoders. At deployment, the path encoder and action decoder generate joint commands from measured states, local paths, and state histories. Dashed arrows indicate supervision.}
    \label{fig:framework}
\end{figure*}

Deployment uses only measured robot states, stored state history, and commanded waypoints, without an external reference pelvis pose or motion generator. We evaluate tracking, ablations, path-noise robustness, and continuous transitions in simulation, and deploy the policy on a 29-degree-of-freedom humanoid.

Our contributions are threefold.

\begin{itemize}
\item We develop a control-oriented motion prior learning framework that combines state-conditioned motion encoding and whole-body reconstruction with cross-condition latent distillation, enabling direct whole-body control from local path commands.
\item We propose a teacher-guided closed-loop optimization method that jointly adapts the path encoder and action decoder through differentiable world-model gradients while preserving motion information through representation constraints and teacher supervision on both offline and student-visited states.
\item We introduce an execution-residual-based path augmentation strategy that improves robustness to local command perturbations while retaining the original whole-body motion supervision.
\end{itemize}

We validate the framework through quantitative simulation experiments and real-time deployment on a 29-DoF A3 humanoid.

\section{Related Work}

\label{sec:related_work}

\subsection{Whole-Body Motion Imitation and Motion Priors}

Reinforcement learning with reference motion tracking is a common approach to natural whole-body motion. DeepMimic~\cite{peng2018deepmimic} combines imitation and task rewards to teach physics-based characters diverse dynamic skills. PHC~\cite{luo2023phc} uses progressive learning for large-scale tracking and recovery from failure states. On humanoid robots, ExBody2~\cite{ji2024exbody2} improves tracking of complex whole-body motions through privileged teacher distillation. SONIC~\cite{luo2026sonic} scales motion data, model capacity, and training to learn a general-purpose whole-body controller. SuperMimic~\cite{liao2026supermimic} uses a shared differentiable world model to improve training efficiency for large-scale motion tracking.

To make learned motion reusable, AMP~\cite{peng2021amp} learns a motion style reward adversarially, ASE~\cite{peng2022ase} embeds diverse skills in a shared latent space, and PULSE~\cite{luo2024pulse} distills a whole-body imitator into a general motion representation for downstream tasks. FMP~\cite{cheng2026fmp} uses flow matching to construct a task-conditioned motion prior that explicitly guides policy learning. Our approach transfers a natural whole-body motion prior to path-conditioned control. A state-conditioned motion encoder and a reconstruction objective produce latents that support action generation and retain motion information for cross-condition distillation.

\subsection{Humanoid Control with Sparse Commands and Path Conditioning}

Several approaches use low-dimensional commands to reduce reliance on complete motion references. ExBody~\cite{cheng2024exbody} combines upper-body motion imitation with lower-body velocity control. OmniH2O~\cite{he2024omnih2o} uses sparse kinematic targets for whole-body teleoperation, and HOVER~\cite{he2025hover} unifies multiple control interfaces through multimode policy distillation. MaskedMimic~\cite{tessler2024maskedmimic} formulates whole-body generation from partial conditions as motion completion and supports keypoints, paths, and text. Dawood et al.~\cite{dawood2026drivingstyle} use whole-body tracking rewards to train a velocity-conditioned policy that reproduces demonstrated styles without an explicit motion reference at inference.

Other approaches combine motion generation and tracking to execute high-level commands. ADHERENT~\cite{viceconte2022adherent} learns whole-body reference trajectories and footstep plans from human motion capture and executes them with a whole-body controller. BeyondMimic~\cite{liao2025beyondmimic} uses guided diffusion to extend whole-body skills to downstream tasks such as waypoint navigation and velocity control. Zhang et al.~\cite{zhang2026wholebody} combine a diffusion motion generator with a motion tracker for terrain-adaptive whole-body control. Our method maps future local paths into a shared motion latent space, allowing the policy to produce whole-body actions directly from path commands and robot observations.

\subsection{Policy Distillation and Closed-Loop Policy Optimization}

Teacher--student distillation transfers skills across observation and control interfaces. PULSE~\cite{luo2024pulse} reuses whole-body skills through latent distillation. ExBody2~\cite{ji2024exbody2}, OmniH2O~\cite{he2024omnih2o}, and HOVER~\cite{he2025hover} use privileged teachers to transfer motion imitation to different control interfaces. DAgger~\cite{ross2011dagger} addresses offline imitation distribution shift by querying the expert on states induced by the student. Following offline latent distillation, we align teacher and student actions on both recorded states and student-visited states to maintain whole-body motion supervision during joint optimization.

Closed-loop fine-tuning can adapt pretrained policies to states encountered during execution. Zhang et al.~\cite{zhang2026wholebody} fine-tune a motion tracker while keeping the generator fixed. REFINE-DP~\cite{gu2026refinedp} uses reinforcement learning to jointly optimize a diffusion motion planner and a whole-body controller, reducing the distribution mismatch between planning and control. SuperMimic~\cite{liao2026supermimic} computes analytic policy gradients through short-horizon predictions of a differentiable world model. We combine differentiable task optimization with teacher supervision on two state distributions. Latent alignment, motion reconstruction, and teacher action supervision help preserve the learned motion prior while the path encoder and action decoder adapt.

\section{Method}
\label{sec:methodology}

We learn a mapping from path commands to natural whole-body motion from large-scale human locomotion capture data. The three-stage framework in Fig.~\ref{fig:framework} learns a motion representation and teacher, distills a path encoder into the motion latent space, and jointly optimizes the policy from student-visited states. We also introduce bounded, residual-based path perturbations to improve input robustness.

\subsection{Problem Formulation and Data Preparation}
\label{subsec:problem}
\label{subsec:data_preparation}

Let $o_t\in\mathbb R^{d_o}$ denote the robot observation at time $t$, including joint positions and velocities, pelvis motion, projected gravity in the body frame, and the previous control action. Let $\mathcal H_t=\{h_{t-n_h+1},\ldots,h_t\}$ denote the length-$n_h$ history of state-derived features $h_t$ defined below. Given the local path command $\mathcal P_t=\{u_{t,k}\}_{k=1}^{N}$ for the next $N$ control steps, the policy is defined as

\begin{equation}
a_t=\pi_\theta(o_t,\mathcal H_t,\mathcal P_t),
\label{eq:path_policy}
\end{equation}

where $a_t\in\mathbb R^{n_a}$ is the normalized joint command and $\theta$ denotes the policy parameters. The path is expressed in the robot's current local frame. Waypoint $k$ is $u_{t,k}=[x_{t,k},y_{t,k},\sin\psi_{t,k},\cos\psi_{t,k}]^\top$, where $x_{t,k}$ and $y_{t,k}$ specify relative planar position and $\psi_{t,k}$ specifies relative body heading. Thus $u_{t,k}\in\mathbb R^4$ and the flattened path input has $4N=240$ dimensions for $N=60$. The preview horizon is $N\Delta t$, where $\Delta t$ is the control period. A human motion prior guides whole-body motion generation because the path leaves joint configurations, gait phase, and whole-body coordination unspecified.

We retarget large-scale human motion capture data spanning different speeds, travel directions, and transitions to obtain humanoid whole-body references. Let $\mathcal M_t=\{m_{t+k}\}_{k=1}^{N}$ denote the whole-body reference synchronized with the local path $\mathcal P_t$. The paired dataset $\mathcal D_{\mathrm{clean}}=\{(\mathcal P_t,\mathcal M_t)\}$ provides supervision for learning and transferring the motion prior under path conditioning.

\begin{figure}[t]
\centering
\includegraphics[width=\columnwidth]{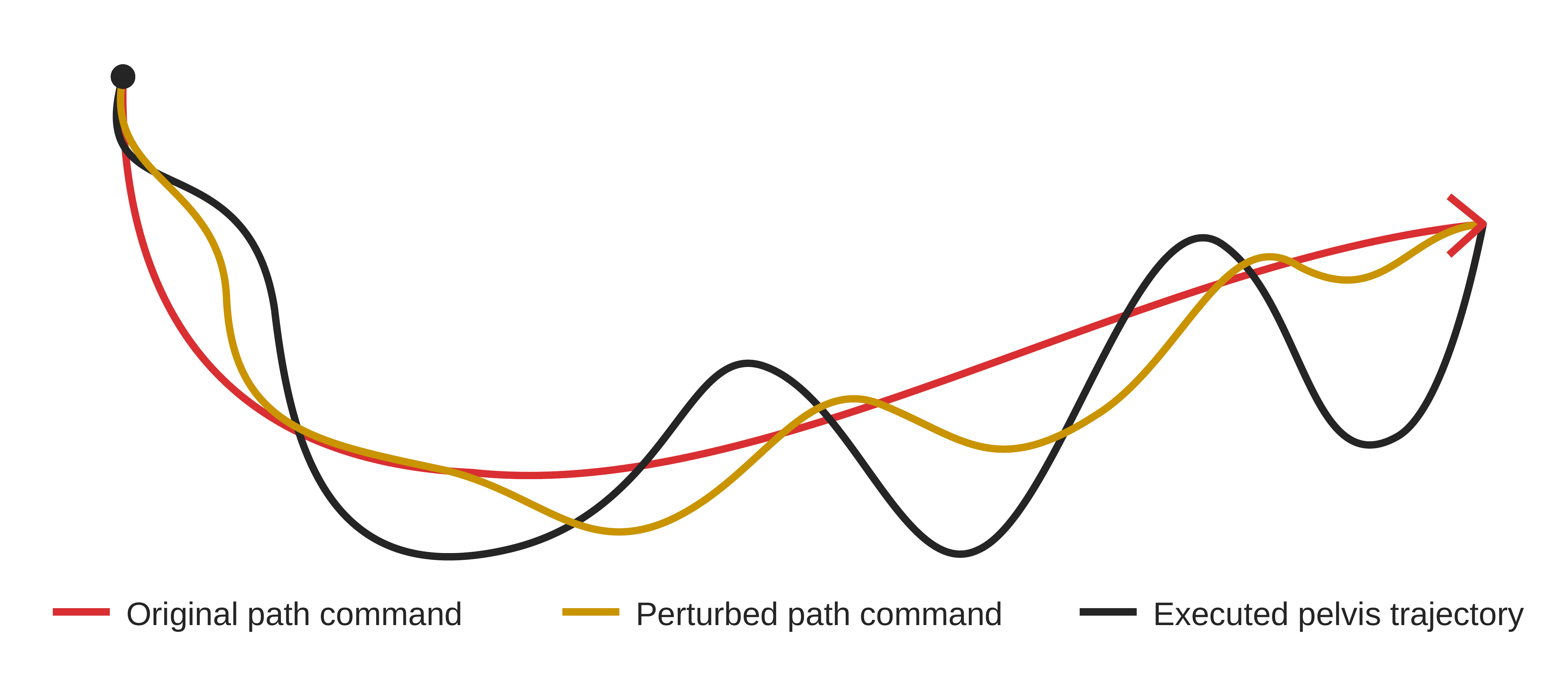}
\caption{Relationship among the original path command, the perturbed path command, and the executed pelvis trajectory.}
\label{fig:path_motion_relation}
\end{figure}

As shown in Fig.~\ref{fig:path_motion_relation}, the nominal path represents the overall locomotion intent, while the executed pelvis trajectory exhibits local oscillations due to periodic stepping. We use these natural oscillations as a reference for determining the scale of path perturbations that preserve the original motion intent.

We perturb the command in each original sample $(\mathcal P_t,\mathcal M_t)$ and retain its whole-body reference, yielding $(\widetilde{\mathcal P}_t,\mathcal M_t)$. The augmented training set is

\begin{equation}
\begin{split}
\mathcal D={}&\underbrace{\{(\mathcal P_t,\mathcal M_t)\}}_{\mathcal D_{\mathrm{clean}}}
 \cup\underbrace{\{(\widetilde{\mathcal P}_t,\mathcal M_t)\}}_{\mathcal D_{\mathrm{aug}}}.
\end{split}
\label{eq:augmented_data}
\end{equation}

This augmentation provides the same whole-body supervision for commands with different local fluctuations, encouraging the policy to follow the overall motion intent without overreacting to local path variations.


\subsection{Control-Oriented Motion Prior Learning}
\label{subsec:motion_prior}

To learn a transferable motion prior, we build a whole-body tracking policy on SuperMimic~\cite{liao2026supermimic}, as shown in Fig.~\ref{fig:framework}(a). The motion encoder takes both the current robot observation and the future whole-body reference so that the latent can represent motion in the context of the current state. The motion encoder $E_M$ and action decoder $D_a$ are defined as

\begin{equation}
\begin{aligned} z_t^M&=E_M(o_t,\mathcal M_t;\theta_M),\\ a_t^M&=D_a(z_t^M,\mathcal H_t;\theta_a), \end{aligned}
\label{eq:motion_encoder}
\end{equation}

where $z_t^M\in[-1,1]^{d_z}$ is the motion latent, $d_z$ is its dimension, and $\theta_M$ and $\theta_a$ are the encoder and decoder parameters. Conditioning on the current observation allows the latent to represent both future intent and the current motion state, enabling subsequent alignment of path- and full-motion-conditioned latents at the same robot state.

Optimizing only the tracking return can favor information needed to generate the current action while discarding structure in future whole-body motion. We therefore introduce a reconstruction decoder $D_r$ that predicts the current observation and future whole-body reference from the motion latent as $\hat y_t^A=D_r(z_t^M)$. The target is $y_t=[\mathcal N_o(o_t),\mathcal N_M(\mathcal M_t)]$, where $\mathcal N_o$ and $\mathcal N_M$ normalize the observation and reference, respectively. The reconstruction loss is

\begin{equation}
\begin{split}
\mathcal L_{\mathrm{rec}}^A=\mathbb E\bigg[&\frac{w_o}{d_o}\|\hat y_t^{A,o}-y_t^o\|_2^2
 +\frac{w_M}{Nd_m}\|\hat y_t^{A,M}-y_t^M\|_2^2\bigg].
\end{split}
\label{eq:reconstruction_loss}
\end{equation}

where $d_m$ is the per-frame reference dimension and $w_o$ and $w_M$ are the reconstruction weights for the observation and reference, respectively. The reconstruction objective encourages the latent to retain whole-body motion structure alongside information needed for dynamic control, providing richer supervision for path-conditioned distillation.

We jointly train the motion encoder, action decoder, and reconstruction decoder using short-horizon differentiable world-model optimization. The objective combines the whole-body tracking return with the reconstruction loss as follows.

\begin{equation}
\mathcal L_A= -\mathbb E[G_{H_A}] +\lambda_A\mathcal L_{\mathrm{rec}}^A,
\label{eq:stage_a_loss}
\end{equation}

Here, $G_{H_A}$ denotes the finite-horizon tracking return from $H_A$ differentiable world-model steps, including the terminal value term, and $\lambda_A$ weights reconstruction. After training, we freeze the motion encoder and action decoder as the whole-body teacher $E_M^T$ and $D_a^T$ for prior transfer and closed-loop policy optimization.

\subsection{Path-Conditioned Motion Prior Distillation}
\label{subsec:path_distillation}

The whole-body teacher requires a future whole-body reference. For tasks that supply only local path commands, we introduce a path encoder $E_P$ that maps commands into the motion latent space through distillation, as shown in Fig.~\ref{fig:framework}(b). Given $o_t$ and $\mathcal P_t$, the encoder produces $z_t^P=E_P(o_t,\mathcal P_t;\theta_P)$, where $\theta_P$ denotes the path encoder parameters. The frozen motion encoder produces the teacher latent $z_t^T=E_M^T(o_t,\mathcal M_t)$. Aligning these latents at the same robot state teaches the path encoder to infer whole-body motion information from the path.

We synchronize the paired dataset $\mathcal D$ from Section~\ref{subsec:data_preparation} with robot observations recorded during whole-body tracking to construct the offline dataset $\mathcal D_{\mathrm{off}}$. The original and perturbed paths share the same reference and teacher latent at each robot state. We freeze $E_M^T$ and $D_a^T$ and train only the path encoder by minimizing the latent error.

\begin{equation}
\mathcal L_B=\mathcal L_{\mathrm{lat}}= \frac{1}{d_z} \mathbb E_{\mathcal D_{\mathrm{off}}} \left[\left\|z_t^P-z_t^T\right\|_2^2\right].
\label{eq:stage_b_loss}
\end{equation}

Only $E_P$ is trainable in Stage B; the motion teacher and action decoder remain frozen. Distillation replaces full-motion conditioning with local path conditioning while retaining the learned action decoder. The initial path-conditioned policy is

\begin{equation}
a_t=D_a^T(E_P(o_t,\mathcal P_t),\mathcal H_t).
\label{eq:initial_path_policy}
\end{equation}

\subsection{Teacher-Guided Closed-Loop Policy Optimization}
\label{subsec:closed_loop}

Offline distillation can lead to compounding errors when the student visits states outside the training distribution during closed-loop execution. A frozen action decoder also limits adaptation to these states. We therefore jointly optimize the path encoder and action decoder from student-visited states, as shown in Fig.~\ref{fig:framework}(c).

Starting with the distilled policy, we roll out the student in simulation and record robot states, observation histories, and the corresponding paths and whole-body references to form the online replay dataset $\mathcal D_{\mathrm{on}}$. From student-visited states, the differentiable world model described in Section~\ref{subsec:motion_prior} predicts short motion rollouts. Maximizing the whole-body tracking return supplies end-to-end gradients to the path encoder and action decoder.

Joint optimization changes both the path-to-latent and latent-to-action mappings, which can erode the learned whole-body motion prior. We use a frozen whole-body teacher to align teacher and student actions on recorded offline states and online student-visited states. Given the same observation $o_t$ and history $\mathcal H_t$, the teacher conditions on $\mathcal M_t$ and the student conditions on $\mathcal P_t$.

\begin{equation}
\begin{aligned} a_t^T&=D_a^T(E_M^T(o_t,\mathcal M_t),\mathcal H_t),\\ a_t^P&=D_a(E_P(o_t,\mathcal P_t),\mathcal H_t). \end{aligned}
\label{eq:teacher_student_actions}
\end{equation}

Both policies receive the same robot observation and observation history. We minimize their action error under each state distribution.

\begin{equation}
\mathcal L_{\mathrm{act}}^d=\frac{1}{n_a}\mathbb E_{\mathcal D_d}
 \big[\|a_t^P-a_t^T\|_2^2\big],\quad d\in\{\mathrm{off},\mathrm{on}\}.
\label{eq:action_supervision}
\end{equation}

Offline supervision $\mathcal L_{\mathrm{act}}^{\mathrm{off}}$ constrains the student's actions on the original motion distribution. Online supervision $\mathcal L_{\mathrm{act}}^{\mathrm{on}}$ queries the whole-body teacher on states actually visited by the student, providing guidance adapted to the current state as the robot departs from the original distribution. The teacher targets are recomputed from the observations and histories recorded during student execution. We query the teacher only on recorded or actual student replay states collected in the simulator, {excluding intermediate imagined states}, and keep its parameters frozen throughout optimization.

During joint optimization, the reconstruction decoder takes the student path latent as input, $\hat y_t^P=D_r(z_t^P)$, rather than the teacher latent. It reconstructs the same normalized observation and future whole-body reference $y_t$ as in Stage A. Using the block weights in~\eqref{eq:reconstruction_loss}, we define
\begin{equation}
\begin{split}
\mathcal L_{\mathrm{rec}}^P=\mathbb E_{\mathcal D_{\mathrm{off}}}\bigg[&\frac{w_o}{d_o}\|\hat y_t^{P,o}-y_t^o\|_2^2\\
&+\frac{w_M}{Nd_m}\|\hat y_t^{P,M}-y_t^M\|_2^2\bigg].
\end{split}
\label{eq:student_reconstruction_loss}
\end{equation}
Both $\mathcal L_{\mathrm{rec}}^P$ and $\mathcal L_{\mathrm{lat}}$ in~\eqref{eq:stage_b_loss} are evaluated on $\mathcal D_{\mathrm{off}}$. The resulting objective is

\begin{equation}
\begin{aligned} \mathcal L_C={}&-\mathbb E[G_{H_C}] +\lambda_{\mathrm{rec}}\mathcal L_{\mathrm{rec}}^P +\lambda_{\mathrm{lat}}\mathcal L_{\mathrm{lat}}\\ &+\lambda_{\mathrm{off}}\mathcal L_{\mathrm{act}}^{\mathrm{off}} +\lambda_{\mathrm{on}}\mathcal L_{\mathrm{act}}^{\mathrm{on}}, \end{aligned}
\label{eq:stage_c_loss}
\end{equation}

where $G_{H_C}$ is the finite-horizon tracking return from the differentiable world model, and $\lambda_{\mathrm{rec}}$, $\lambda_{\mathrm{lat}}$, $\lambda_{\mathrm{off}}$, and $\lambda_{\mathrm{on}}$ are the corresponding loss weights. We jointly optimize the path encoder, action decoder, and reconstruction decoder. World-model gradients improve closed-loop tracking, while the latent and action constraints help preserve the learned whole-body motion structure.

Deployment retains only $E_P$ and $D_a$. Let $R_t$ be the measured body-to-world rotation, $R_z(\chi_t)$ the upright rotation at the measured yaw, and $\rho$ the row-wise flattening of the first two rotation-matrix columns. We construct the current observation and history features as
\begin{equation}
\begin{aligned}
b_t&=[q_t-q_0;\dot q_t;\omega_t^b;g_t^b;a_{t-1}],\\
\chi_t&=\operatorname{atan2}((R_t)_{21},(R_t)_{11}),\\
o_t&=[b_t;\rho(R_t)],\quad
h_t=[b_t;\rho(R_t^\top R_z(\chi_t))].
\end{aligned}
\label{eq:deployment_observation}
\end{equation}
Here $q_0$ is the nominal joint configuration; $\omega_t^b$ and $g_t^b=R_t^\top[0,0,-1]^\top$ are body-frame angular velocity and projected gravity; and $a_{t-1}$ is the previous applied joint target normalized about $q_0$. Thus $b_t\in\mathbb R^{93}$ and $o_t,h_t\in\mathbb R^{99}$. The ten-frame history is initialized by repeating the first sample. Its attitude feature uses measured yaw, requiring no external reference pelvis pose. The complete input is $[o_t;\operatorname{vec}(\mathcal P_t);\operatorname{vec}(\mathcal H_t)]\in\mathbb R^{1329}$ ($99+240+990$). Full-body references provide training supervision only; the teacher, reconstruction decoder, and world model are removed at deployment.

\section{Experiments}

\label{sec:experiments}

We evaluate the framework in simulation and on a physical humanoid. The experiments examine the three training stages, preservation of the motion prior, and the ability to execute diverse path commands and continuous transitions. Hardware experiments assess physical execution and real-time deployment.

\begin{figure*}[!t]
\centering
\includegraphics[width=0.82\textwidth]{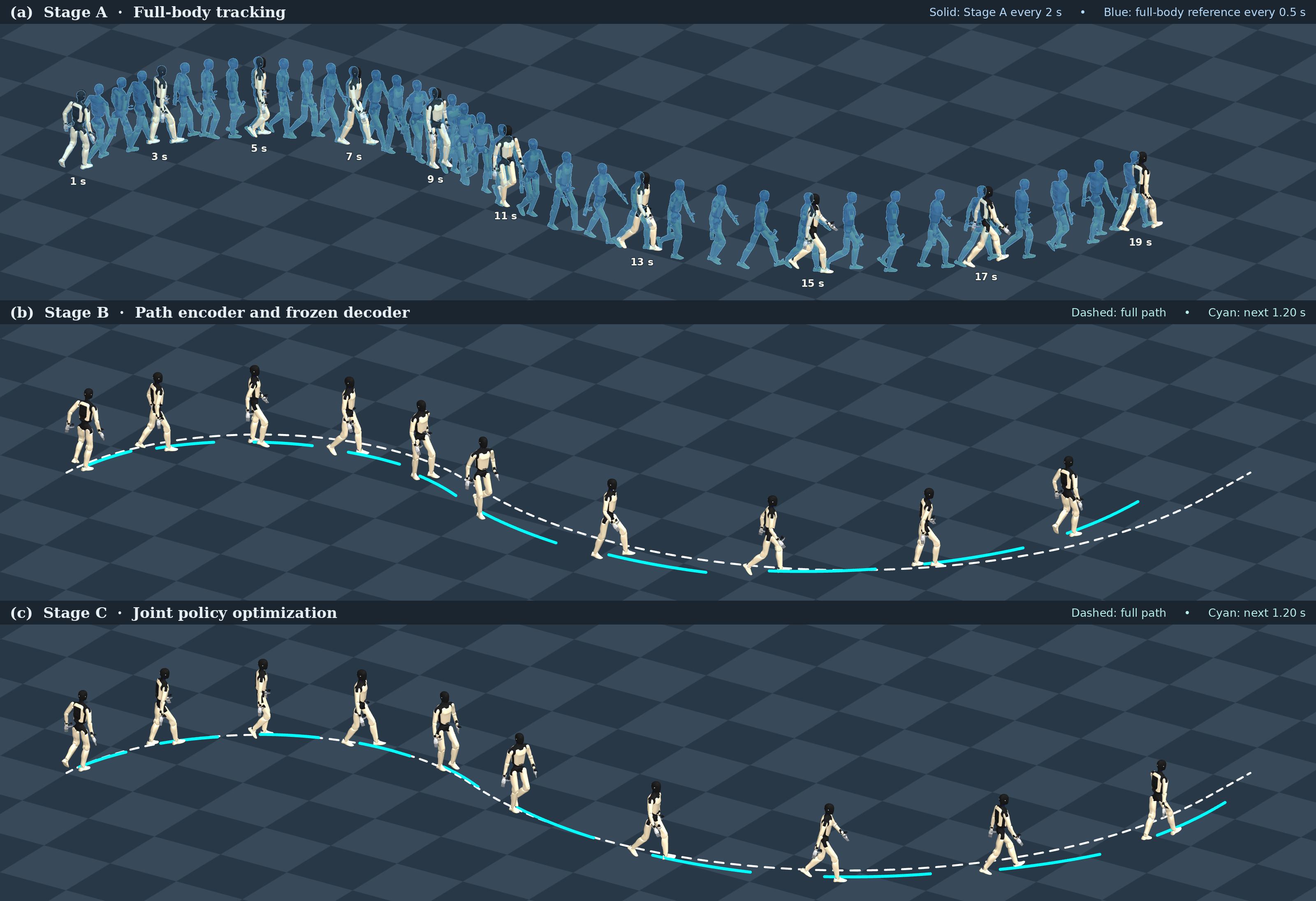}
\caption{Simulated motion across the three training stages. (a) Stage A tracks full-body references. Solid robot poses are shown every 2 s, and translucent blue reference poses are shown every 0.5 s. (b) Stage B uses the path encoder and frozen action decoder. (c) Stage C uses the jointly optimized policy. The dashed white line denotes the full command path, and cyan denotes the current 1.2-s preview.}
\label{fig:stage_abc_comparison}
\end{figure*}

\subsection{Experimental Setup}

\label{subsec:experimental_setup}

We use the A3 humanoid with 29 actuated degrees of freedom and train on 47 hours of human motion capture spanning different speeds, travel directions, and motion transitions. The policy runs at 50 Hz with a physics time step of 5 ms in simulation. Each command contains 60 future waypoints, corresponding to a 1.2-s preview. Table~\ref{tab:implementation} lists the input dimensions, architecture, and training parameters.

\begin{table}[t]
\caption{Network architecture, deployment inputs, and training parameters.}
\label{tab:implementation}
\centering\small
\renewcommand{\arraystretch}{0.94}
\setlength{\tabcolsep}{4pt}
\begin{tabular}{ll}
\toprule
Parameter & Value\\
\midrule
Action dimension $n_a$ & 29\\
Current observation / history frame & 99 / 99\\
Path / history / total input & 240 / 990 / 1329\\
Per-frame reference dimension $d_m$ & 73\\
Latent dimension $d_z$ & 32\\
Observation history length $n_h$ & 10\\
Number of waypoints $N$ & 60\\
Control frequency & 50 Hz\\
Hidden layer widths & $(2048,1024,512,256)$\\
Imagination horizons $H_A,H_C$ & 32, 16\\
Training iterations (A/B/C) & 100k / 100k / 100k\\
Reconstruction weight $\lambda_A$ & 1.0\\
$\lambda_{\mathrm{rec}},\lambda_{\mathrm{lat}}$ & 0.1, 0.1\\
$\lambda_{\mathrm{off}},\lambda_{\mathrm{on}}$ & 0.1, 0.1\\
\bottomrule
\end{tabular}
\end{table}

Quantitative evaluation uses 100 paired path--motion trajectories. All methods use identical test commands, initial robot states, and simulation settings. 

\begin{figure*}[!t]
\centering
\begin{minipage}[t]{0.242\textwidth}
\centering
\includegraphics[width=\linewidth]{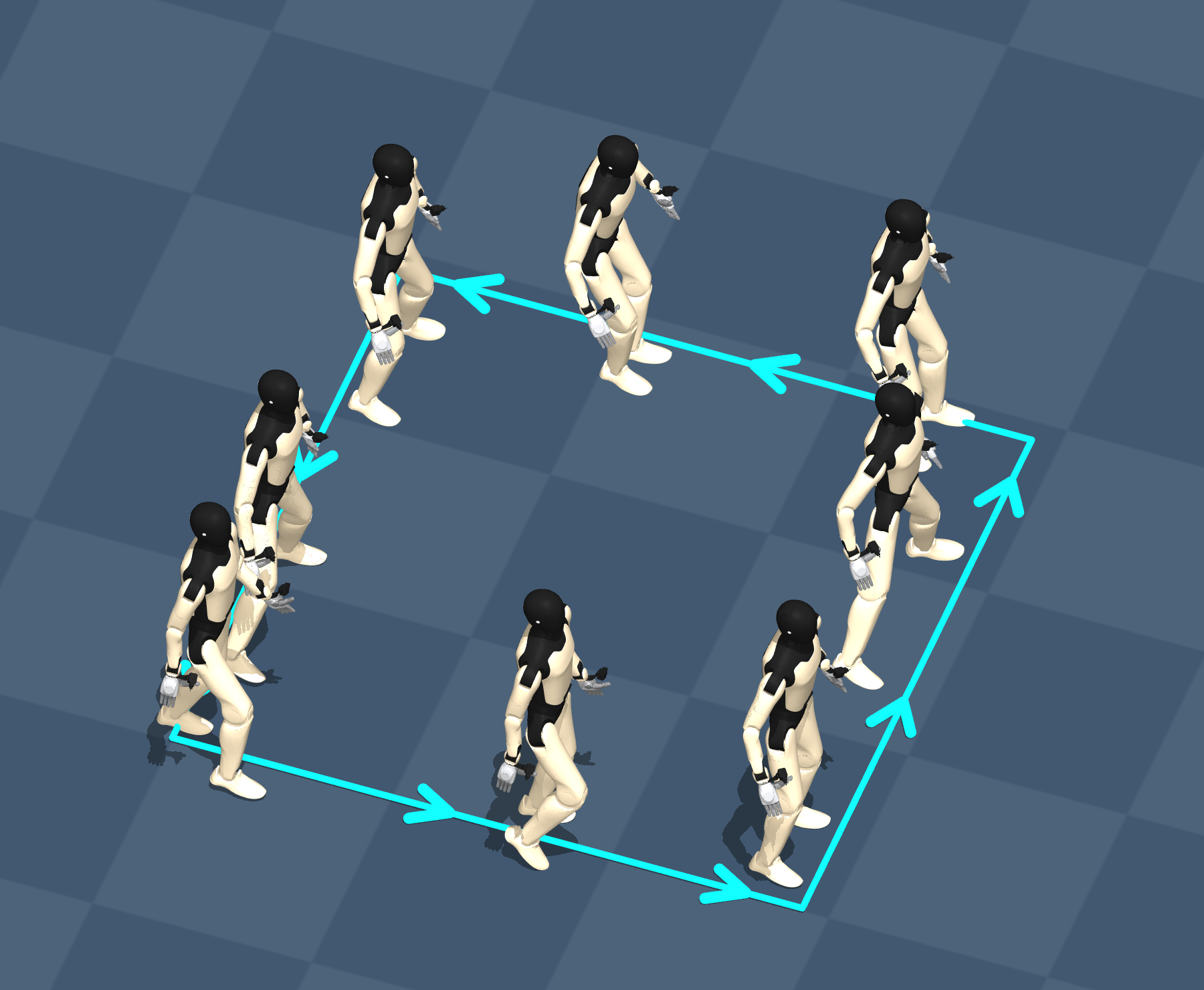}\\[1pt]
{\footnotesize (a) Fixed heading}
\end{minipage}\hfill
\begin{minipage}[t]{0.242\textwidth}
\centering
\includegraphics[width=\linewidth]{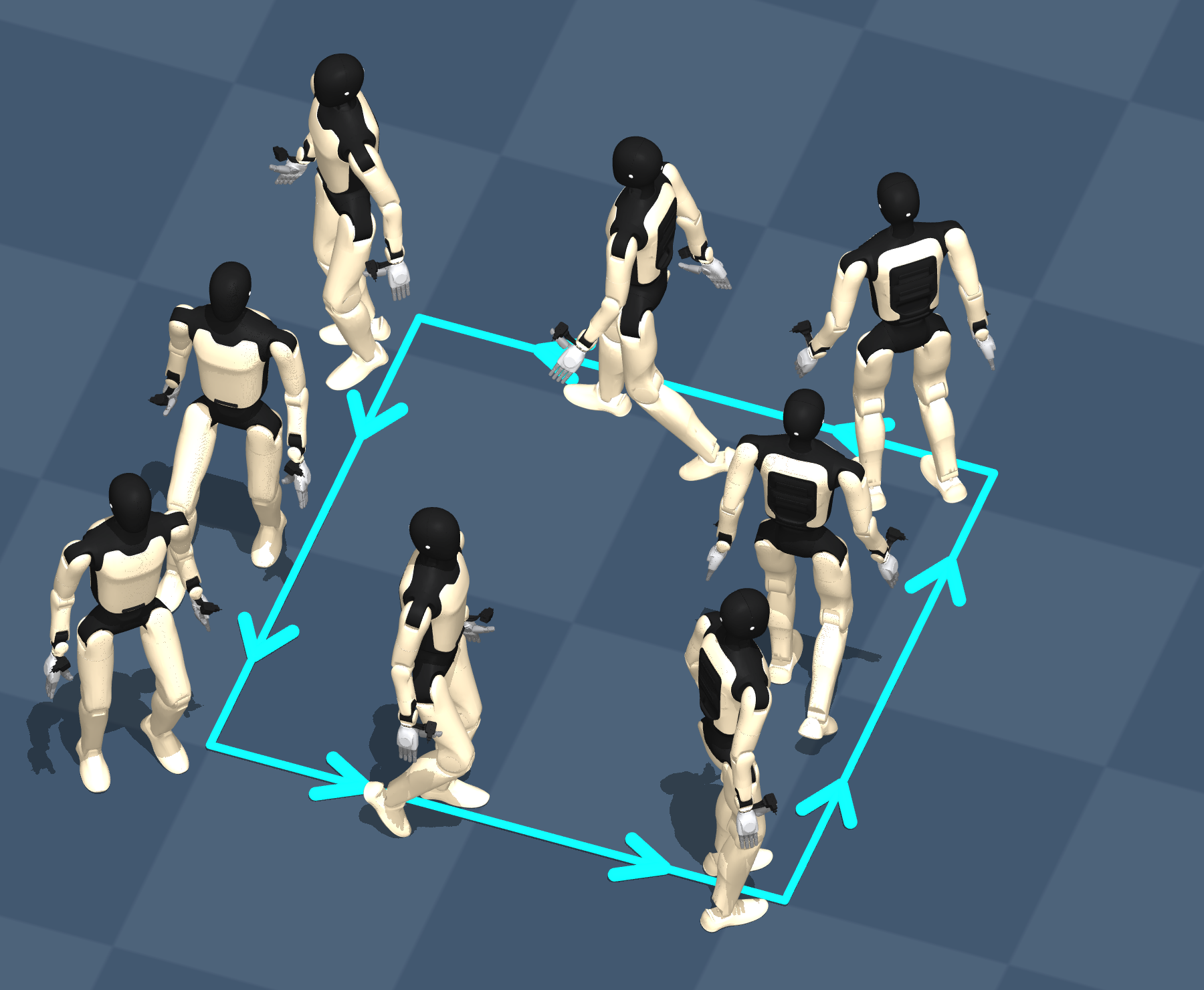}\\[1pt]
{\footnotesize (b) Varying heading}
\end{minipage}\hfill
\begin{minipage}[t]{0.242\textwidth}
\centering
\includegraphics[width=\linewidth]{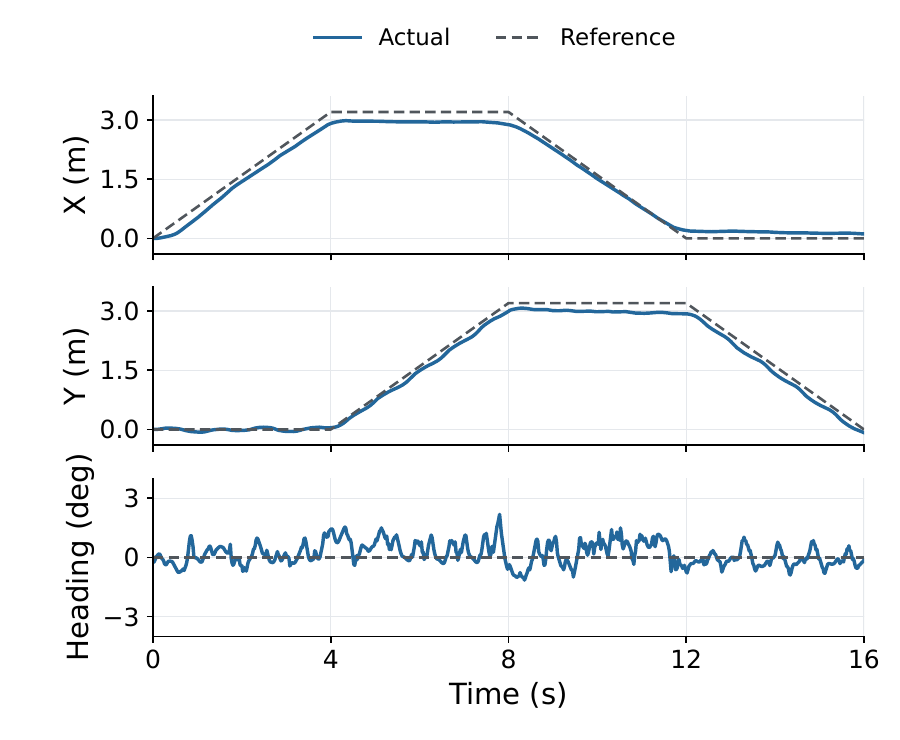}\\[1pt]
{\footnotesize (c) Fixed-heading tracking}
\end{minipage}\hfill
\begin{minipage}[t]{0.242\textwidth}
\centering
\includegraphics[width=\linewidth]{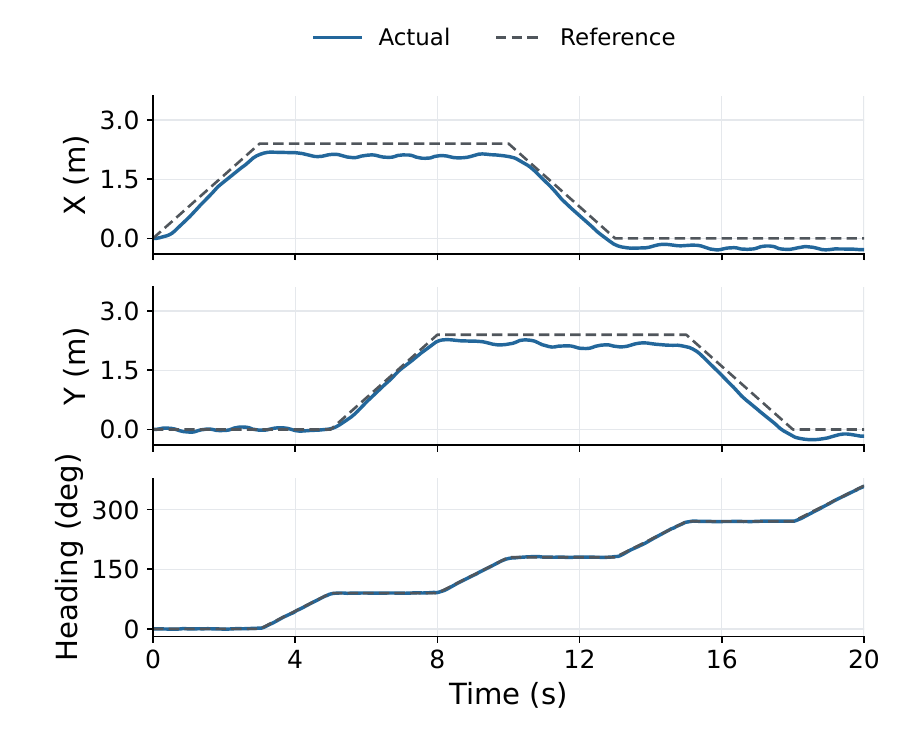}\\[1pt]
{\footnotesize (d) Varying-heading tracking}
\end{minipage}
\par\smallskip
\begin{minipage}[t]{0.485\textwidth}
\centering
\includegraphics[width=\linewidth]{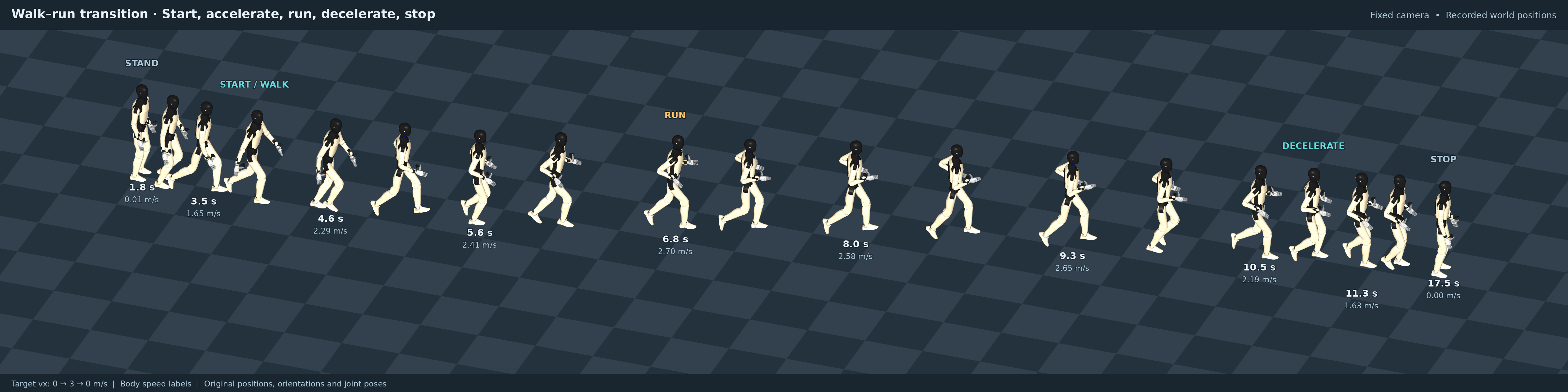}\\[1pt]
{\footnotesize (e) Continuous walk--run transition}
\end{minipage}\hfill
\begin{minipage}[t]{0.485\textwidth}
\centering
\includegraphics[width=\linewidth]{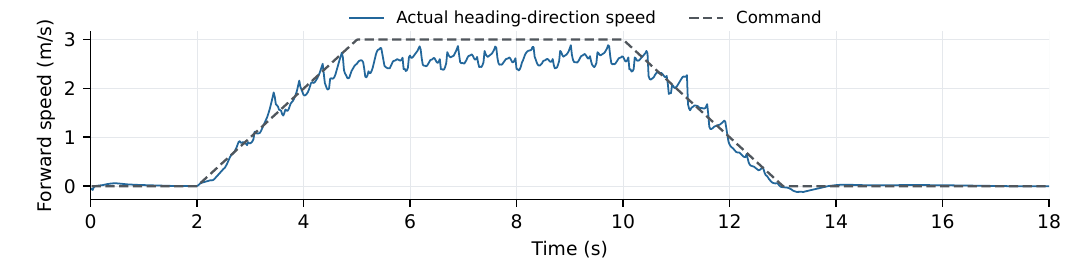}\\[1pt]
{\footnotesize (f) Heading-direction speed tracking}
\end{minipage}
\caption{Path-conditioned locomotion in simulation. (a), (b) Square routes with fixed and varying heading. (c), (d) Position and heading tracking. (e), (f) Walk--run transition and heading-direction speed tracking under a $0\rightarrow3\rightarrow0\,\mathrm{m/s}$ command. Solid blue: actual; dashed gray: reference.}
\label{fig:versatile_simulation}
\end{figure*}

\subsection{Quantitative Evaluation and Ablation Studies}
\label{subsec:paired_results}

We evaluate path execution and whole-body motion fidelity. Path execution metrics are planar velocity tracking error $E_v$, body heading tracking error $E_\psi$, and motion completion rate (CR). Following large-scale whole-body motion tracking work~\cite{luo2023phc}, we quantify fidelity to the retargeted human reference using root-aligned whole-body position error $E_{\mathrm{pose}}$ and velocity error $E_{\mathrm{vel}}$.

\begin{equation}
\begin{aligned}
 E_{\mathrm{pose}}&=\frac{1}{TJ}\sum_{t=1}^{T}\sum_{j=1}^{J}
 \|b_{t,j}-b_{t,j}^{\mathrm{ref}}\|_2,\\
 E_{\mathrm{vel}}&=\frac{1}{(T-1)J}\sum_{t=1}^{T-1}\sum_{j=1}^{J}
 \|\dot b_{t,j}-\dot b_{t,j}^{\mathrm{ref}}\|_2.
\end{aligned}
\label{eq:motion_quality}
\end{equation}

Here, $b_{t,j}=R_z(\psi_t)^\top(p_{t,j}-p_{t,\mathrm{root}})$ is the position of keypoint $p_{t,j}$ in its corresponding root-local frame. $T$ and $J$ denote sequence length and the number of keypoints, respectively. Keypoint velocities are computed by differencing local positions. Planar velocity and heading errors compare executed root pose increments over a fixed time window with the commanded path. The completion rate is the fraction of trajectories that reach the prescribed duration without falling or terminating early.
\begin{figure*}[t]
\centering
\includegraphics[width=0.92\textwidth]{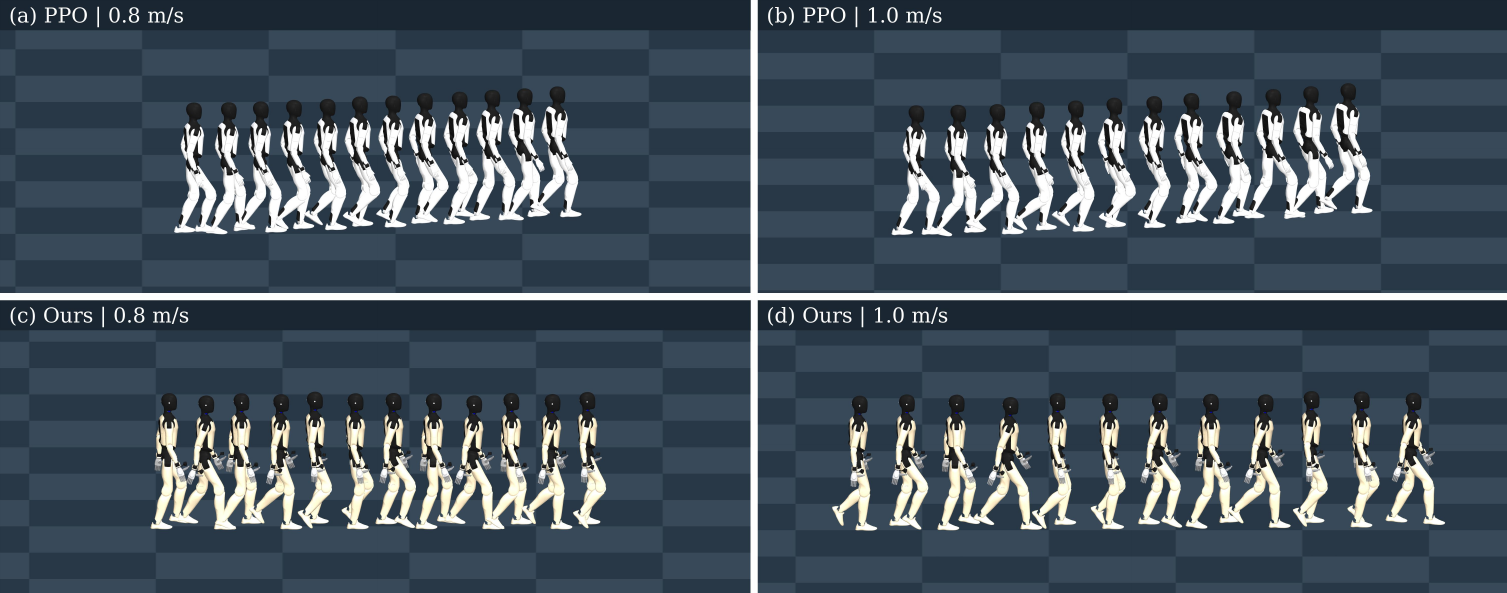}
\caption{Qualitative locomotion comparison between PPO (top) and our method (bottom) at commanded speeds of 0.8\,m/s (left) and 1.0\,m/s (right).}
\label{fig:human_prior_ppo}
\end{figure*}

\subsubsection{Evaluation of the Three-Stage Framework}

We evaluate policies from all three stages on the same 100 paired path--motion trajectories in MuJoCo. Stage C uses the 50k checkpoint selected on the validation set. Table~\ref{tab:paired_tracking} reports the results.

\begin{table}[t]
\caption{Quantitative evaluation of the three-stage framework. Bold denotes the best results among the evaluated path-conditioned policies.}
\label{tab:paired_tracking}
\centering\small
\setlength{\tabcolsep}{2.4pt}
\begin{tabular}{lcccc}
\toprule
Method & $E_v\downarrow$ & $E_\psi\downarrow$ & $E_{\mathrm{pose}}\downarrow$ & $E_{\mathrm{vel}}\downarrow$\\
 & (m/s) & (${}^\circ$) & (cm) & (m/s)\\
\midrule
Teacher A$^\dagger$ & 0.130 & 2.75 & 1.67 & 0.082\\
Distilled B & 0.229 & 3.91 & 6.48 & 0.290\\
\textbf{Ours C} & \textbf{0.117} & \textbf{2.88} & \textbf{2.69} & \textbf{0.126}\\
\bottomrule
\end{tabular}
\par\smallskip
\parbox{\columnwidth}{\footnotesize $\dagger$ Teacher A uses full future motion references and serves as a performance reference. Direct comparison is between path-conditioned policies.}
\end{table}

All three policies complete 100\% of the trajectories. Compared with Stage B, Stage C reduces $E_v$, $E_\psi$, $E_{\mathrm{pose}}$, and $E_{\mathrm{vel}}$ by 48.9\%, 26.4\%, 58.4\%, and 56.7\%, respectively. These results show that closed-loop joint optimization improves both path execution and whole-body fidelity. Using path commands and robot observations, Stage C approaches the tracking performance of the full-reference teacher while retaining natural motion characteristics. The accompanying video shows representative executions.

Fig.~\ref{fig:stage_abc_comparison} illustrates execution at each stage. The overlay of solid robot poses and translucent reference poses in Stage A shows whole-body tracking. Stages B and C show execution after switching from full-motion references to local path commands. The dashed white and cyan lines distinguish the complete command path from the finite preview visible to the policy. The figure complements the quantitative comparison of motion fidelity and path execution in Table~\ref{tab:paired_tracking}.

\subsubsection{Qualitative Comparison of Locomotion Patterns}
\label{subsec:human_motion_prior}

Fig.~\ref{fig:human_prior_ppo} compares representative locomotion patterns of our controller and an existing velocity-conditioned PPO policy at commanded speeds of 0.8 and 1.0\,m/s. Both policies complete the 12-s trials. Our controller exhibits more extended stance configurations and larger arm excursions, whereas the PPO policy exhibits greater knee flexion and smaller arm movements.

\subsubsection{Ablation Studies}

We evaluate motion reconstruction and teacher guidance using three ablated policies. \emph{w/o Reconstruction} removes the motion reconstruction objective in Stages A and C. \emph{w/o Teacher} removes Stage C teacher action supervision on both recorded offline states and student-visited states. \emph{w/o Both} removes both mechanisms. We evaluate all policies on the same 100 paths in a paired comparison.

\begin{table}[t]
\caption{Ablation of motion reconstruction and teacher guidance. $E_v$ and $E_{\mathrm{vel}}$ are in m/s, $E_\psi$ is in degrees, and $E_{\mathrm{pose}}$ is in cm.}
\label{tab:ablation}
\centering
\small
\setlength{\tabcolsep}{3.0pt}
\begin{tabular}{lcccc}
\toprule
Method & $E_v\downarrow$ & $E_\psi\downarrow$ & $E_{\mathrm{pose}}\downarrow$ & $E_{\mathrm{vel}}\downarrow$\\
\midrule
w/o Reconstruction & 0.127 & 3.69 & 2.94 & 0.152\\
w/o Teacher & 0.133 & 3.78 & 3.33 & 0.152\\
w/o Both & 0.125 & 3.54 & 3.49 & 0.153\\
\midrule
Ours & \textbf{0.117} & \textbf{2.88} & \textbf{2.69} & \textbf{0.126}\\
\bottomrule
\end{tabular}
\end{table}

As shown in Table~\ref{tab:ablation}, removing motion reconstruction or teacher guidance increases whole-body position error by 9.3\% and 23.8\%, respectively, relative to the full method. Compared with the policy that removes both mechanisms, the full method reduces whole-body position and velocity errors by 22.9\% and 17.6\%, respectively. All four policies achieve a completion rate of 100\%. These results indicate that both mechanisms contribute to preserving whole-body motion fidelity.

\subsubsection{Robustness to Path Perturbations}
\label{subsec:pathnoise}

Table~\ref{tab:pathnoise} compares our method with training without path augmentation (w/o Path Aug.). Lateral noise is injected along the path normal at $k\sigma_r$, where $\sigma_r=2.99\,\mathrm{cm}$ is the high-frequency execution residual standard deviation. Errors use the clean path and human reference.

\begin{table}[!t]
\centering
\caption{Robustness to lateral path noise scaled by the high-frequency residual standard deviation $\sigma_r=2.99\,\mathrm{cm}$. Errors use the clean path and human reference. Lower is better.}
\label{tab:pathnoise}
\small
\setlength{\tabcolsep}{3pt}
\begin{tabular}{lcccc}
\toprule
 & \multicolumn{2}{c}{$E_{\mathrm{pose}}$ (cm)} & \multicolumn{2}{c}{$E_v$ (m/s)} \\
\cmidrule(lr){2-3}\cmidrule(lr){4-5}
Noise level & Ours & w/o Path Aug. & Ours & w/o Path Aug. \\
\midrule
Clean & \textbf{2.690} & 2.834 & \textbf{0.117} & 0.136 \\
$0.5\sigma_r$ & \textbf{3.047} & 6.727 & \textbf{0.135} & 0.168 \\
$1.0\sigma_r$ & \textbf{4.017} & 7.388 & \textbf{0.152} & 0.242 \\
$1.5\sigma_r$ & \textbf{4.625} & 8.287 & \textbf{0.184} & 0.305 \\
$2.0\sigma_r$ & \textbf{5.488} & 11.566 & \textbf{0.218} & 0.351 \\
$3.0\sigma_r$ & \textbf{7.044} & 13.431 & \textbf{0.296} & 0.439 \\
\bottomrule
\end{tabular}
\end{table}

Clean-input pose errors are similar, but augmentation yields lower errors at every noise level. At $2\sigma_r$, $E_{\mathrm{pose}}$ decreases from 11.566 to 5.488\,cm (52.6\%), and $E_v$ from 0.351 to 0.218\,m/s (37.9\%). These results support improved motion fidelity and path execution accuracy under input perturbations.

\begin{figure}[!t]
\centering
\begin{minipage}[t]{0.485\columnwidth}
\centering
\includegraphics[width=\linewidth]{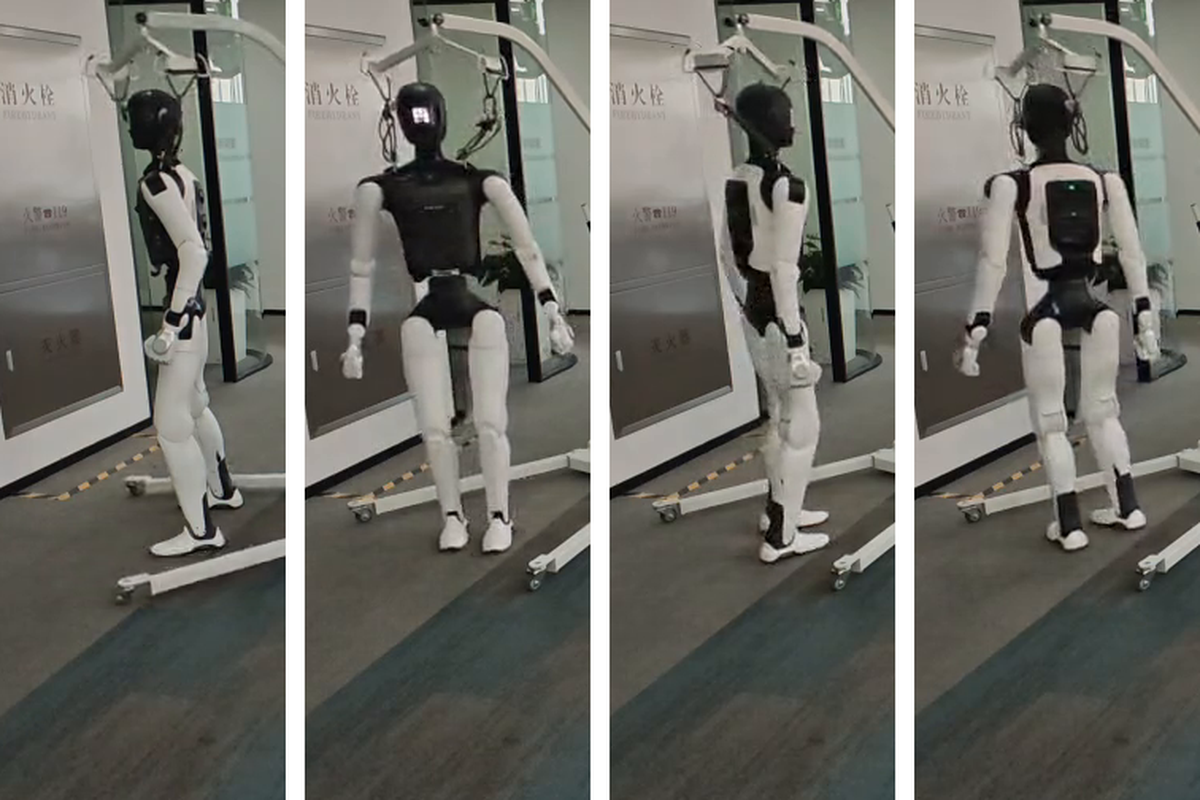}\\[1pt]
{\footnotesize (a) Turning in place}
\end{minipage}\hfill
\begin{minipage}[t]{0.485\columnwidth}
\centering
\includegraphics[width=\linewidth]{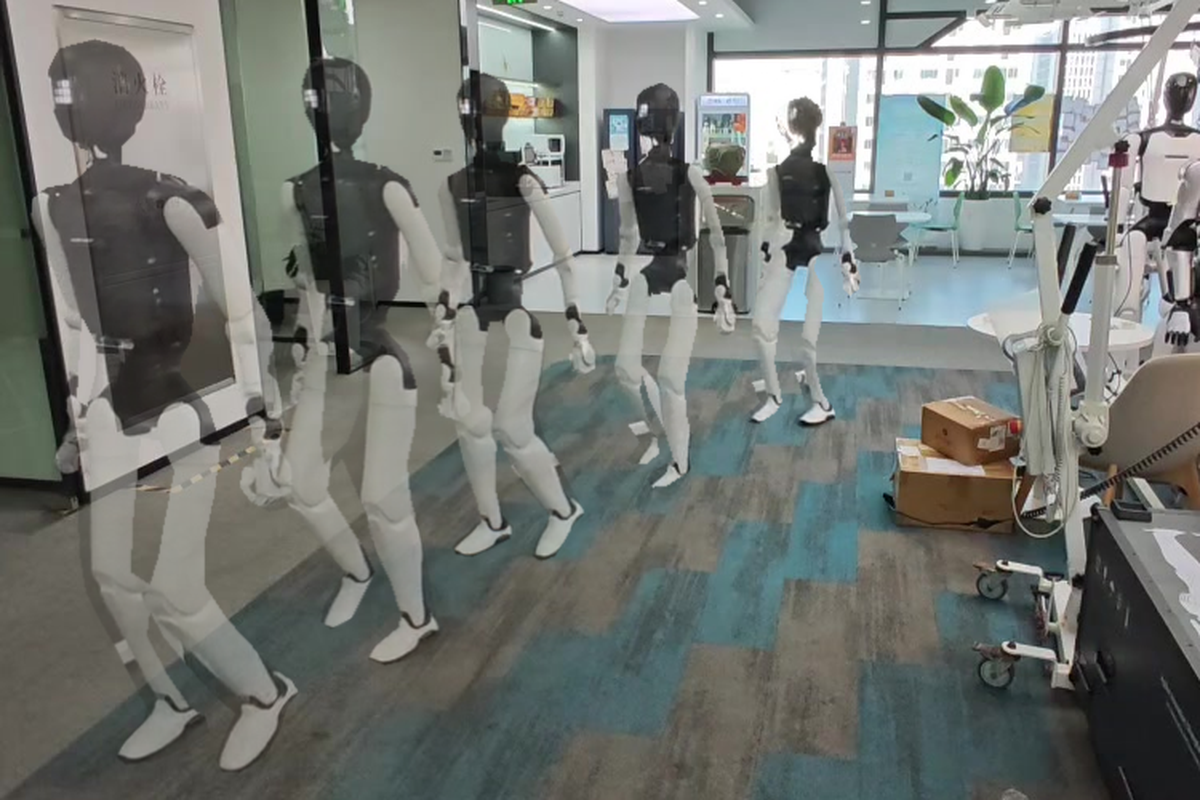}\\[1pt]
{\footnotesize (b) Lateral walking}
\end{minipage}
\par\vspace{4pt}
\begin{minipage}[t]{0.485\columnwidth}
\centering
\includegraphics[width=\linewidth]{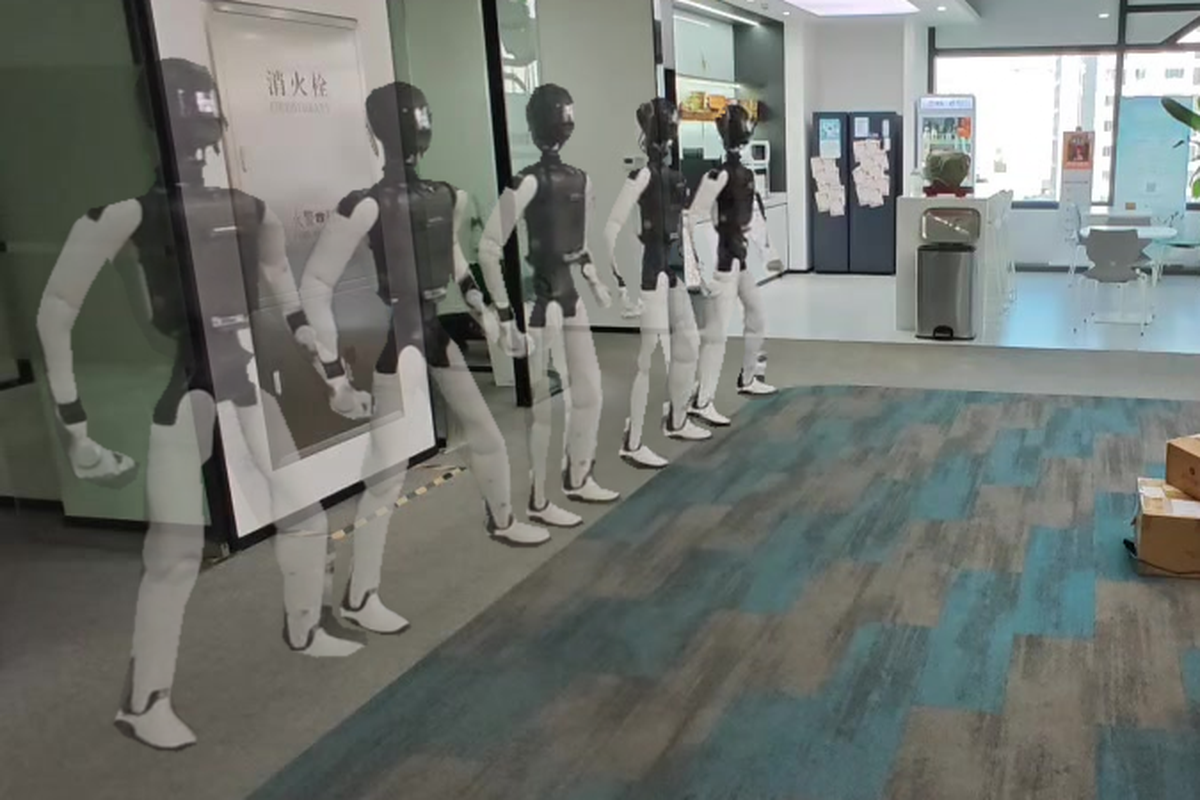}\\[1pt]
{\footnotesize (c) Backward walking}
\end{minipage}\hfill
\begin{minipage}[t]{0.485\columnwidth}
\centering
\includegraphics[width=\linewidth]{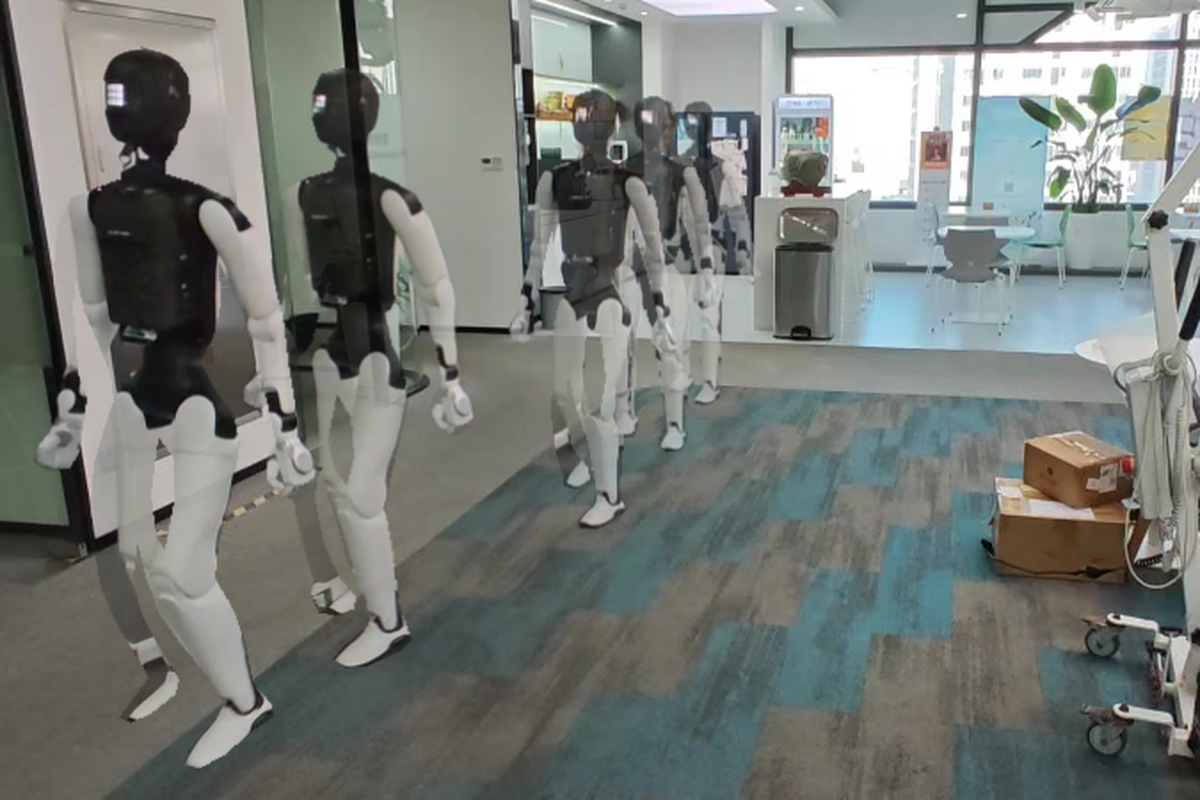}\\[1pt]
{\footnotesize (d) Forward walking}
\end{minipage}
\caption{Physical A3 experiments: (a) turning in place; (b) lateral walking; (c) backward walking; (d) forward walking.}
\label{fig:hardware_experiments}
\end{figure}

\subsection{Versatile Path-Conditioned Locomotion}

\label{subsec:path_evaluation}

We assess the policy on multidirectional locomotion, body heading control, and continuous speed changes. A time-parameterized local path provides a preview of future translation and heading, allowing one policy to generate whole-body motion for different commands.

Figs.~\ref{fig:versatile_simulation}(a) and (b) show square paths with fixed and varying body heading, respectively. With fixed heading, the robot moves forward, laterally, backward, and laterally in the opposite direction. With varying heading, it continuously adjusts its heading for straight walking and turning. These trials demonstrate independent control of travel direction and body heading.

Figs.~\ref{fig:versatile_simulation}(c) and (d) compare the recorded world-frame positions and body heading with their references for the same two square-route runs.

In Fig.~\ref{fig:versatile_simulation}(e), the commanded forward speed gradually increases from 0 to 3 m/s and then returns to zero. Without an explicit gait-switching mechanism, the same policy stands, starts, walks, accelerates, runs, decelerates, and stops. Fig.~\ref{fig:versatile_simulation}(f) compares the commanded speed with the actual horizontal velocity projected onto the current body heading for the same run. The accompanying video shows additional whole-body motions at different speeds, travel directions, and path geometries.

\subsection{Hardware Experiments}

\label{subsec:hardware}

We deploy the policy on the physical 29-DoF A3 humanoid at 50 Hz using the measured-state inputs in~\eqref{eq:deployment_observation} and local path commands. The policy runs on the onboard RK3588, with a mean network inference time of 2.286 ms and a 95th-percentile inference time of 2.353 ms.

The hardware trials in Fig.~\ref{fig:hardware_experiments} demonstrate turning in place and lateral, backward, and forward walking. These examples qualitatively illustrate changes in body heading and travel direction under the unified path-conditioned policy. The turning sequence is shown as consecutive cropped video frames, while walking is visualized by overlaying robot poses from multiple instants. A safety support rig was used during recording; the operator and rig are omitted from the walking overlays.

\section{Conclusion}
\label{sec:conclusion}

We presented a three-stage framework for learning motion priors for human-like path-conditioned whole-body control, together with bounded path perturbations derived from execution residuals. State-conditioned motion latents and reconstruction establish the prior, latent distillation transfers it across conditioning interfaces, and differentiable world-model gradients and teacher guidance on two state distributions support joint closed-loop optimization from student-visited states. All three stages achieved 100\% completion on 100 paired simulation trajectories. Stage C substantially reduced path and root-aligned whole-body errors relative to Stage B and approached the full-reference teacher. A unified path interface supported multidirectional locomotion, independent heading control, and continuous transitions in simulation, and the policy was deployed on the 29-degree-of-freedom A3 humanoid. Future work will extend this framework to long-horizon autonomous locomotion on complex terrain and under external interaction disturbances.

\bibliographystyle{IEEEtran}
\bibliography{references}

\end{document}